\documentclass[
  aip,
  amsmath,amssymb,
  reprint,
  onecolumn
]{revtex4-1}

\usepackage{graphicx}
\graphicspath{ {./figures/} }
\usepackage{color}
\usepackage{hyperref}
\makeatletter
\def\@email#1#2{%
  \endgroup
  \patchcmd{\titleblock@produce}
    {\frontmatter@RRAPformat}
    {\frontmatter@RRAPformat{\produce@RRAP{*#1\href{mailto:#2}{#2}}}\frontmatter@RRAPformat}
    {}{}
}%
\makeatother

\begin{document}

\title[Ultra-Low-Latency Streaming Inference]{Ultra-Low-Latency Streaming Inference for Fusion and XFEL Control Systems}
\author{Gregory Morse}
\affiliation{Department of Physics of Complex Systems, E\"otv\"os  Lor\'and  University, P\'{a}zm\'{a}ny P\'{e}ter s\'{e}t\'{a}ny 1/a, Budapest, 1117, Hungary}

\author{Benjamin Mencer}\email{bmencer@stanford.edu}
\affiliation{Institute for Computational and Mathematical Engineering, Stanford University, Stanford, CA, USA}
\affiliation{SLAC National Accelerator Laboratory, Menlo Park, CA, USA}

\author{Barna F\"{u}l\"{o}p Vill\'{a}m}
\affiliation{Department of Physics of Complex Systems, E\"otv\"os  Lor\'and  University, P\'{a}zm\'{a}ny P\'{e}ter s\'{e}t\'{a}ny 1/a, Budapest, 1117, Hungary}

\author{Jack Hirschman}
\affiliation{SLAC National Accelerator Laboratory, Menlo Park, CA, USA}

\author{Semin Joung}
\affiliation{University of Wisconsin, Madison, Wisconsin, USA}

\author{David Smith}
\affiliation{University of Wisconsin, Madison, Wisconsin, USA}

\author{Mark Kostuk}
\affiliation{General Atomics, San Diego, CA, USA}

\author{Ryan Coffee}
\affiliation{SLAC National Accelerator Laboratory, Menlo Park, CA, USA}

\author{Peter Rakyta}
\affiliation{Department of Physics of Complex Systems, E\"otv\"os  Lor\'and  University, P\'{a}zm\'{a}ny P\'{e}ter s\'{e}t\'{a}ny 1/a, Budapest, 1117, Hungary}

\begin{abstract}
Real-time control of high-rate scientific instruments requires fast and deterministic machine-learning inference that is tightly integrated with data acquisition and communication hardware.
We present an ultra-low-latency inference engine that combines statically scheduled Language Processing Unit execution, an FPGA-based interface, and optimized host networking that is together evaluated against demonstrative scientific models from magnetic confinement fusion-energy and x-ray free-electron laser domains.
End-to-end measurements show that data movement can dominate the inference-accelerator execution time while kernel-bypass networking and low-precision I/O reduce overall latency as well as timing variability with negligible loss of numerical accuracy.
Across fusion diagnostics and x-ray pulse-characterization workloads, the measured end-to-end latency span approximately $10$--$220~\mu\mathrm{s}$.
The resulting heterogeneous architecture provides a practical foundation for batch-size-one streaming inference and AI-enabled real-time control feedback in high-rate scientific instruments.
\end{abstract}

\maketitle

\section{Introduction}
The rapid growth of Physical artificial intelligence (AI) systems---real-world AI-enabled robotics---will drive the transition through the next industrial revolution.
A key challenge to this is the enablement of robots to perform tasks that support and enhance human capabilities rather than replace human effort. 
To achieve this, we must deploy trained AI models that can process information continuously and efficiently in real time. 
This process, known as inference, involves running an AI model to make predictions or decisions. 
It must be fast, power-efficient, and capable of operating at speeds far beyond human decision-making since our goal is not to replicate human activities nor simply match the speed of human collaboration. 
We instead aim to use this new technological revolution to accomplish tasks that were previously considered impossible.
Toward that end, this team has focused on the Language Processing Unit (LPU), developed by Groq and licensed by NVIDIA in December 2025~\cite{groqnvidia2025} as an architecture that can serve streaming batch-size-one inferences with rates that exceed human reaction speeds by 1000x.

The location of inference is a first-order system consideration for autonomous physical systems. 
Cloud-hosted inference can provide substantial computational capacity, but it also places network transport, congestion, and service availability on the critical path between sensing and actuation.
Edge computing instead moves computation and working storage closer to the data source, reducing response time and wide-area bandwidth requirements while improving resilience to intermittent connectivity and limiting the exposure of potentially sensitive data~\cite{shi2016edge,satyanarayanan2017edge}.
For closed-loop systems, these properties are essential because a prediction that arrives after the control deadline can be unusable regardless of its numerical accuracy.
Near-sensor inference shifts the optimization target from model accuracy alone to the joint behavior of the model, runtime, hardware, memory system, and communication path~\cite{deiana2022fastml}. 

At the Linac Coherent Light Source II (LCLS-II) x-ray free-electron laser (XFEL), this ultra-high throughput inference approach is being pursued directly at the detector.
X-ray sensors like the ePixUHR internally uses readout Application-Specific Integrated Circuits (ASICs) to stream full frames at many tens to hundreds of kilohertz with per-chip data rates exceeding $10$~Gbps~\cite{king2023epixuhr,sandberg2025gtreadout}.
On-chip compression ASICs reduce this volume before it leaves the sensor~\cite{rasheedi2025mac}, Field-Programmable Gate Array (FPGA)-based edge inference achieves sub-microsecond latencies on angular-streaking electron spectrometer data~\cite{rahimifar2024edgeml}, for example, and direct-attached accelerators have been proposed for batch-size-one inference within the data-acquisition path~\cite{kraus2022edgeai}.

Edge platforms operate under constraints of power, memory, and thermal budgets that differ significantly from traditional data-center worklaods; this makes inference latency, energy consumption, numerical accuracy, and model footprint into highly coupled system-level design objectives.
The MLPerf Tiny benchmark therefore evaluates latency, energy, and accuracy together, while work on MicroNets demonstrates that model architectures can be designed explicitly to satisfy device-specific memory and latency constraints~\cite{banbury2021mlperfTiny,banbury2021micronets}.
In continuous control applications, batch-size-one throughput and predictable end-to-end latency are particularly important because measurements arrive sequentially and decisions cannot generally be delayed to form large inference batches~\cite{fowers2018brainwave}.

Both fusion reactor experiment and X-ray Free-Electron Laser (XFEL) facilities generate high-rate diagnostic data streams whose full transfer to remote compute resources can consume valuable time and bandwidth.
An XFEL is an accelerator-based light source in which relativistic electron bundles pass through magnetic undulators to produce ultrashort, intense, and coherent x-ray pulses~\cite{pellegrini2016xfel}.
Placing inference near the instrument allows raw measurements to immediately inform active and autonomous experimental decision controls or otherwise be transformed into compact scientific information. %
Within a tokamak reactor, by making state estimates, classifications, and automatic control decisions at the device can significantly shorten the feedback path for autonomous stability control and also reduce unnecessary data movement.
Recent neural surrogates for real-time plasma reconstruction and low-latency x-ray pulse characterization illustrate this transition from offline analysis toward embedded, streaming scientific intelligence~\cite{Shousha_2024,JackAPLML2025}. 
Already, FPGA-based deployments have pushed neural-network inference to microsecond-scale latencies in particle-physics trigger systems and tokamak diagnostics~\cite{duarte2018hls4ml,wei2024hbtep}. 
High-level FPGA programming frameworks have been central to this progress, from dataflow compilation with Maxeler's MaxCompiler for the Compact Muon Solenoid (CMS) Level-1 trigger at the Large Hadron Collider (LHC)~\cite{summers2017maxcompiler} to the SLAC Neural Network Library (SNL), whose run-time reloadable model weights enable adaptive FPGA inference at the edge of the LCLS-II data chain~\cite{herbst2022snl} and, more recently, within the DIII-D tokamak (General Atomics) plasma control system for real-time edge-localized-mode forecasting from beam emission spectroscopy signals~\cite{dave2026diiid}.
These two applications that span disparate domains but represent functional similarity for autonomous controls motivate our inference architecture that treats deterministic execution and I/O latency as integral parts of the model deployment rather than as external implementation details.

In this work, we have developed an ultra-low-latency (ULL) inference engine based on LPU hardware for deterministic, batch-size-one execution of streaming machine learning workloads.
The system integrates the LPU with an FPGA-based gate-keeping interface that bridges deterministic accelerator execution with non-deterministic data sources and host networking.
We evaluate complete memory-to-memory inference loops, including input and output transmission, rather than considering accelerator compute time in isolation.
To reduce communication overhead, we incorporate Data Plane Development Kit (DPDK)~\cite{dpdk_project} based kernel-bypass networking and investigate low-bit-width I/O compression directly within the inference workflow.
As test examples to demonstrate the ULL inference in critical control systems we have chosen a set of domain specific inference models that span two key application domains, fusion energy and x-ray laser facilities, both of which have pressing needs for autonomous active AI-based control systems~\cite{degrave2022magnetic}. 
In the fusion energy domain, the computational complexity of full-fidelity plasma state reconstructions precludes their use in real-time streaming control systems.
This has motivated the development of neural network surrogates of those simulations for the sake of real-time use for informing reactor controller models.
As part of the signal processing of the high fidelity diagnostics that inform such neural networks, trained embedding models that automatically transform the analog sensor signals into the actionable information, such as disruption likelihood~\cite{kates2019disruption} or the presence of Alfv\'en eigenmodes~\cite{jalalvand2022ae}, are another case where ULL is required in the streaming inference for reactor controller input.
The second domain of concern is that of XFELs, where machine learning already enables shot-by-shot prediction of the x-ray pulse properties from accelerator data~\cite{sanchezgonzalez2017xfel}.
One of the driving motivations for AI-accelerated controls in XFELs is the fact that each relativistic electron bunch that produces the x-ray laser pulse can be modulated with a number of techniques, many of which could in principle operate at very high control rates. 
For example, spatial-light-modulator-based spectral shaping of the photoinjector drive laser has recently been shown to imprint programmable multi-peaked temporal structure on the electron bunch and the resulting x-ray emission at LCLS-II~\cite{hirschman2026shaping}. 
Given the number of control parameters and the speed at which they can actuate, XFELs provide a clear example where AI-accelerated ULL control systems would have a direct impact on autonomous operations~\cite{duris2020bayesian}. 
Pairing such source-level actuators with single-shot x-ray pulse diagnostics evaluated by fast edge inference~\cite{JackAPLML2025} would close the control loop from the photoinjector laser to the detector, with a latency budget set by end-to-end inference paths of the kind characterized in this work.

\section{Method}

\subsection{Machine Learning Models implemented in the ULL inference engine}

We evaluate four machine learning workloads selected to span different model architectures, computational demands, and I/O requirements.
Consistent Automatic Kinetic Equilibrium \cite{CAKE} (CAKE) neural network (CAKE-NN) \cite{Sterling_DigitalTwin} and the beam emission spectroscopy (BES) model \cite{SeminJoung2026,Abby} address real-time diagnostics and control for magnetically confined fusion plasmas.
The Dispersion-Controlled Nonlinear Synthesis model (DCNS) for photocathode laser shaping \cite{Jack_DCNS_LSTM} and the so-called CookieML model \cite{kraus2022edgeai,SambaNova_2022} for individual x-ray pulse temporal reconstruction from attosecond angular streaking measurements \cite{Nick2018} address both ends of the x-ray free-electron laser facility, the injector and the terminal pulse-to-pulse diagnostic reconstruction.
Together, these examples range from lightweight feed-forward inference to recurrent and composite neural-network pipelines with substantially larger data-transfer requirements.
This diversity allows us to evaluate the ULL inference engine across both computation-limited and I/O-limited operating regimes across functionally similar but uniquely distinct application domains.

\paragraph*{CAKE-NN model} 
The CAKE-NN model is a surrogate ML-model--a fully connected feed-forward neural network that also includes switch statements that are dependent on the configuration of the tokamak--that reconstructs the magnetically confined plasma density profile based on the magnetic fields measured by an array of sensors. 
For the operation and real-time control of the magnetically confined plasma in a tokamak fusion reactor, the community has adopted a plasma density shape reconstruction tool called CAKE that was initially developed and implemented at General Atomics' DIII-D tokamak \cite{CAKE} and then extended more broadly. 
CAKE enables not only the signal fitting and parameter selection for the plasma equilibrium fitting algorithm called EFIT~\cite{lao1985efit}, but it also supports improved error in the equilibrium used for magneto hydrodynamic calculations. 
Unfortunately, the computational complexity of CAKE precludes its use in real-time streaming control systems, which have traditionally relied on simplified real-time equilibrium reconstructions~\cite{ferron1998rtefit}.
This has motivated the development of a neural network surrogate, CAKE-NN~\cite{Shousha_2024,Sterling_DigitalTwin}. 
The full fidelity CAKE therefore serves to provide the ground truth used for training its own ML-based surrogate for real-time use, CAKE-NN.

\paragraph*{BES model} 
We benchmark another fusion case with our compilation of a custom inference model that is currently under development as a Genesis Mission Phase 1 award for the real-time streaming interpretation of disruption signals in the magnetically confined plasmas for tokamak fusion reactors.
This model is being developed as a real-time disruption likelihood metric based on the BES instrument outfitted by the University of Wisconsin at the DIII-D Tokamak reactor mentioned above~\cite{mckee1999bes}.
Unlike CAKE-NN, which uses magnetic diagnostics to reconstruct the plasma state, the BES model analyzes spatially resolved optical spectra fluctuations emitted by the plasma.
It maps these fluctuations to an instability probability that can inform a controller designed to preserve reactor stability.
The model builds on BES-ELMnet, a convolutional network that forecasts edge-localized-mode onsets from DIII-D BES measurements of pedestal turbulence~\cite{joung2024beselmnet}.
BES-ELMnet was later extended to enable explainable, tokamak-agnostic forecasting, including zero-shot transfer to the KSTAR tokamak~\cite{SeminJoung2026}.
Since the plasma fluctuations are in the many tens of kilohertz frequency domain, this model ingests continuous signal inputs across many tens of signal channels with sampling rates in the mega-samples per second range.

At the DIII-D reactor, the BES signals are streamed into the real-time plasma control system through dedicated low-latency digitization and interconnect infrastructure~\cite{kim2026shield}, where FPGA-based neural-network inference for edge-localized-mode forecasting has recently been demonstrated~\cite{dave2026diiid}.
Under the expectation of real-time active stabilization control well below the millisecond latency time-frame, we aim for inference latencies in the microsecond scale.
From computational perspective, the BES model is a spatio-temporal convolutional network
$f_\theta$ that maps a short space--time window of multi-channel BES intensity $X\in\mathbb{R}^{T\times 8\times 8}$ to a coarse logit map
$Y=f_\theta(X)\in\mathbb{R}^{1\times 2\times 2}$, with predicted event probabilities $\hat{P}=\sigma(Y)$.
Spatially independent one-dimensional convolutions (kernel size of~$7$, channel widths $1\to 8\to 16\to 32$), each followed by batch normalization~\cite{ioffe2015batchnorm}, ReLU, and max-pooling, extract a temporal feature trajectory at every pixel of the $8\times 8$ viewing grid. 
These trajectories are collapsed by averaging over the remaining time axis to yield a feature field $Z\in\mathbb{R}^{32\times 8\times 8}$.
A subsequent two-dimensional CNN (channel widths $32\to 64\to 64$, $3\times 3$ kernels with analogous normalization, nonlinearity, and pooling) aggregates spatial context and downsamples the grid to
$2\times 2$, after which a $1\times 1$ convolution produces the final logits.

\paragraph*{DCNS model}
Another example case that we address for streaming inference arises from the x-ray laser community by the use of a Long-Short Term Memory (LSTM) model~\cite{hochreiter1997lstm} to accelerate simulations of DCNS, a computationally intensive non-linear optical wave-mixing and amplification process with the ultimate goal of real-time adaptive control of x-ray laser photo-cathode drive laser pulses.
In this case the wave propagation with non-linear mixing requires sufficiently small simulation time-steps for the joint time-frequency distributions of the multiple mixed laser fields for use in a so-called split-step Fourier method~\cite{hardin1973ssfm}.
The split step method requires for each time-step a half-step of the fields in the time-domain, then a Fourier transform into frequency domain for a frequency mixing calculation, and then back to the time domain for a second half-step propagation.
This iterative calculation consumes all but 5\% of the computational time for the full simulation, and thus motivates leveraging the capacity for a sufficiently expressive neural network to approximate the non-linear functional mapping from input starting parameters to output final amplified pulse output.
If such a surrogate forward model could be trained, as in Ref.~\cite{Jack_DCNS_LSTM}, then it is in the interest of the XFEL community--really any non-linear laser up-conversion community--to compile such a model for real-time adaptive control.
The DCNS conversion modeled here is part of the programmable photo-injector shaping system recently demonstrated at LCLS-II~\cite{hirschman2026shaping}.

\paragraph*{CookieML pulse number classification model}
The last test case that is also centrally relevant to the XFEL community is our compilation of the LSTM module in a composite model used in the diagnostic reconstruction of the x-ray pulses \cite{JackAPLML2025} that arise from the self-amplification spontaneous emission (SASE) process~\cite{bonifacio1984sase}.
The complexity of these SASE x-ray laser pulses can partly be controlled through the use of various accelerator tuning parameters like bunch compression, depth of saturation undulators, and electron bunch charge, many of which both fluctuate on a shot-to-shot basis and can be modulated on the milliseconds to seconds timescales.
Several efforts are underway to develop complementary diagnostics. 
One example is passive streaking, which measures the electron bunch directly~\cite{Alberto_PassiveStreaker}. 
Such measurements could help constrain the CookieML LSTM model's inferred output.
Thus again ULL inference will have an active role to play in the near future of accelerator control systems as exemplified at the LCLS-II XFEL.

\subsection{ULL inference engine}

\begin{figure}[ht]
  \centering
  \includegraphics[width=0.5\textwidth]{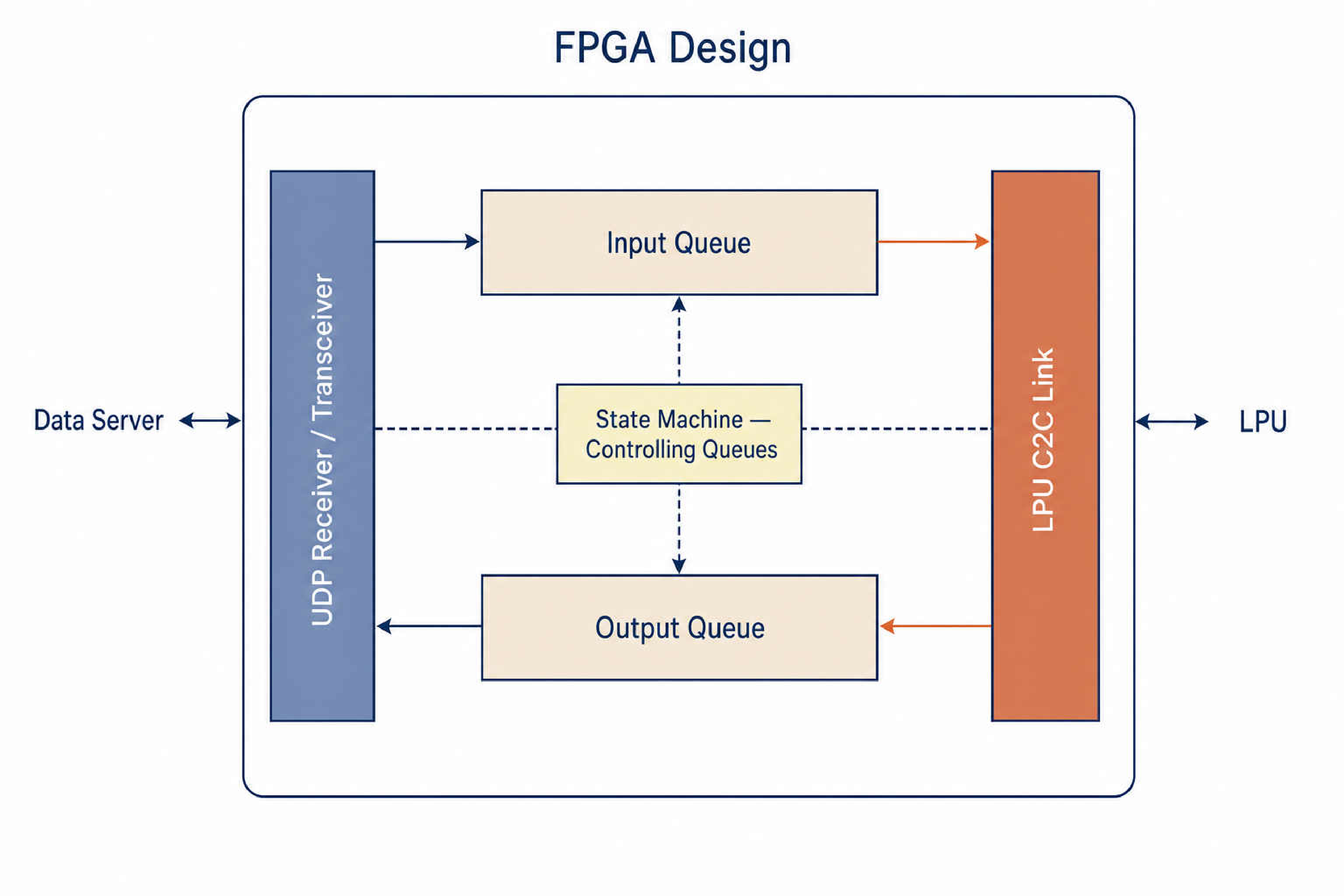}
  \caption{Schematic of the FPGA implementation that gates communication between non-deterministic input sources and the deterministic LPU C2C interface. The design contains input and output data queues, a UDP controller for receiving and transmitting detector or data-server traffic, and an IP core that manages lane alignment, signal-integrity checks, and vectorized data exchange with the LPU over the QSFP28 C2C link. 
  }
  \label{fig:FPGA_design}  
\end{figure}

The ULL inference engine is based on the LPU architecture.  The LPU organizes on-chip memory, vector units, and matrix units as a functionally sliced dataflow machine, allowing very efficient data movement between the arithmetic units.  A central property of the architecture is its deterministic execution: reactive hardware structures such as caches are avoided, and the compiler statically schedules computation and data movement.  As a result, the order of operations and the required number of clock cycles can be known before execution, a requirement for repeatable ULL inference.  LPU's chip-to-chip (C2C) interconnect extends this deterministic model beyond a single device by scheduling vector transfers over point-to-point links at predetermined times so that multiple chips can operate as a tightly synchronized inference fabric rather than as an unpredictable packet-switched network of computational resources~\cite{abts2020tsp,abts2022tsm}.
Interfacing deterministic LPU hardware with non-deterministic CPU-based systems or edge instruments, such as detectors, is a non-trivial task because the C2C connectors on the LPU chips follow custom link training and data transmission protocol (different from standard ethernet frames) for ULL applications supported by deterministic inter-chip data transmission. 
 Thus, the LPU hardware cannot be connected directly to ethernet devices. To overcome this incompatibility, ULL uses an FPGA-supported ``gatekeeping'' mechanism to collect the necessary inference data from non-deterministic hardware and forward it to the Groq hardware for processing.
\begin{figure}[ht]
  \centering
  \includegraphics[width=0.8\textwidth]{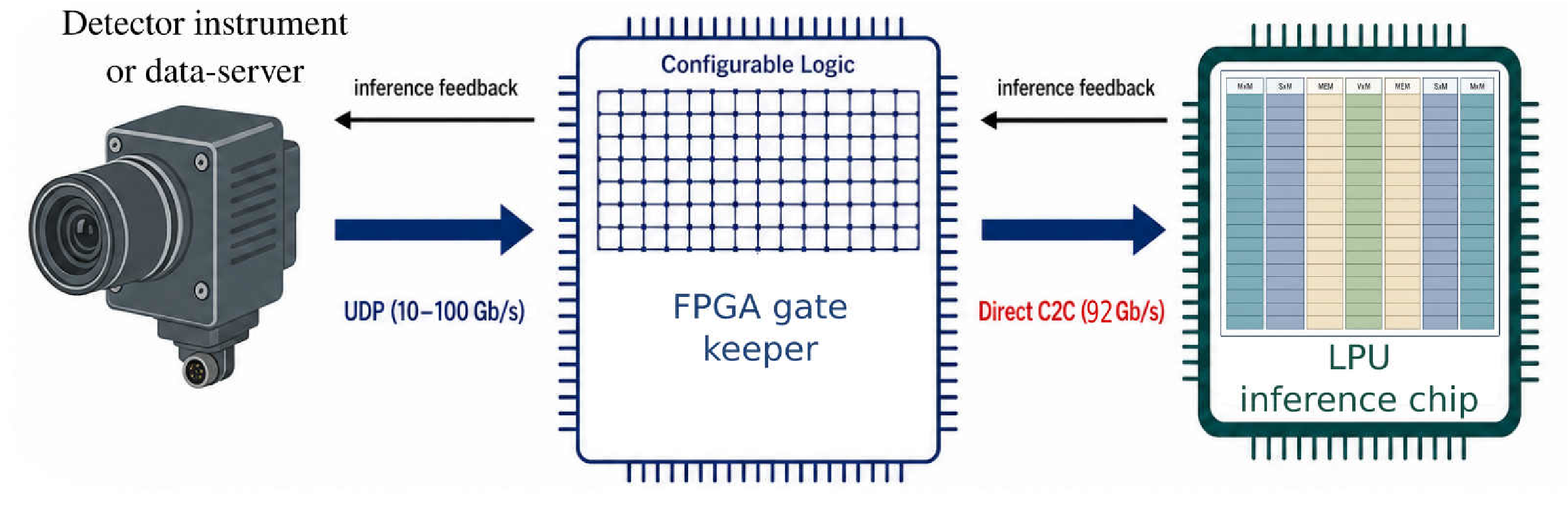}
  \caption{System-level schematic of the ULL inference engine. The FPGA acts as a gatekeeping interface between non-deterministic data sources, such as a detector or data server connected over UDP data channel, and the deterministic LPU execution fabric. Inference data are collected on the FPGA, packetized into $320$-byte C2C vectors, and exchanged with the LPU over the QSFP28 link using \emph{notify}, \emph{read}, \emph{write}, and CSR control messages described in the main text. 
  }
  \label{fig:ULL_design}  
\end{figure}
The intellectual-property (IP) core on the FPGA chip manages the synchronization of the lane alignment and the verification of the signal integrity over a QSFP28 cable linking the FPGA to the LPU. After hardware bring-up, which initializes the FPGA and also uploads the inference program to the LPU, the latter sends a \emph{notify} message to the FPGA specifying the amount of data required to execute the machine learning model sitting on the LPU. While this information can be encoded in a single number it is still encapsulated in a 320-byte vector.
This vector size arises because of the high degree of vectorization on the LPU such that 320-byte vectors are the smallest data chunks on the chip.
The second QSFP port of the FPGA is connected to the network card of a data server, or directly to a detector instrument, from which the inference input data are streamed. In our demonstration implementation, this link was realized via $10$~Gbps bidirectional User Datagram Protocol (UDP) transfer between the FPGA and the data server.
The FPGA design itself, as depicted in Fig.~\ref{fig:FPGA_design}, is composed from two data queues, one UDP controller block to manage UDP receiver and transciever and an IP block interfacing the LPU C2C port.
After collecting the necessary amount of data on the FPGA to run the inference, the FPGA sends a control and status register (CSR) message to the LPU to change its state by starting the execution of the inference program.
The inference program on the LPU issues a \emph{read} command (again encapsulated within a 320-byte vector) that is sent to the FPGA instructing it to start streaming the data towards the LPU.

The first $320$-byte chunk of the inference input is expected to arrive after a fetch latency of $560$ LPU clock cycles ($900$~MHz LPU clock) following the \emph{read} command. 
The minimum safe latency was determined empirically.
The subsequent $320$-byte vectors that compose the input data are received with a cadence of $25$ clock cycles on the LPU.
That is, each LPU vector follows the previous one after a delay of $25$ clock cycles.
This delay aligns well with the $100$~Gbps bandwidth of the QSFP28 connection: at the $900$~MHz clock frequency of the LPU chips, the described procedure provides $92.16$~Gbps of payload bandwidth.
The remaining $7.84$~Gbps of link capacity is used to transmit an additional $8$ bytes that encode the packet header and also to provide a safety margin that prevents over-subscription of the link.
Each LPU vector is transmitted over the link as ten $32$-byte chunks, aligning with the bit width of the channel.
The FPGA sends the data over $10$ consecutive clock cycles at a kernel frequency of $360$~MHz.
It is important to note that all transmissions over the C2C channel of the LPU chip occur in the stated units of $320$-byte vectors. 
If the actual inference input size is not a multiple of $320$ bytes, the input is zero-padded to the nearest larger multiple of $320$ bytes before transmission. 
This padding also prevents unwanted residual data from the small C2C buffer from being included in the transmitted input.

The transmission of the inference results follows a very similar logic. The output is padded with zeros up to the nearest multiple of $320$ bytes and then transmitted back to the FPGA with a cadence of $25$ LPU clock cycles.
The first transmitted vector encapsulates a \emph{write} command, together with the number of vectors to be transmitted, instructing the FPGA to store the subsequently transmitted payload vectors. Finally, after the successful completion of the inference, the LPU sends a \emph{notify} command to the FPGA indicating the amount of data required for the next inference loop.

\paragraph*{Programming the LPU engine} 
Because the LPU can execute multiple instructions in a single clock cycle using a Very-Long-Instruction-Word (VLIW) architecture, operation scheduling and precise orchestration of data movement are essential for achieving high-performance LPU implementations.
To support this process, the former Groq engineering team developed the Groq compiler to automate resource planning and instruction scheduling. (In our experiment we used version $11$ of the Groq Compiler)
The compiler can consume high-level model descriptions derived directly from PyTorch~\cite{paszke2019pytorch} or ONNX model representations.
After appropriate model tuning, these representations can be translated into programs executable on the LPU.
Careful planning of the instruction schedule can influence the resulting program flow and substantially reduce the number of clock cycles required for execution.
To obtain optimal performance, the models must also be designed for mixed-precision computation, because there are some limitations in the supported data types for some specific arithmetic operations on the LPU chip~\cite{abts2020tsp}. 
For instance, the matrix-multiply planes on the chip operate with float16 inputs and float32 outputs, similar to but not directly an artifact of Ref.~\cite{ieee754_2019}, using a carefully designed accumulation buffer to prevent numerical overflows.
The element-wise inverse can be implemented as the square of an inverse square-root operation, but with reduced mantissa-bit support for float32 inputs.
Operations such as $\exp_2()$ and $\log_2$ also support only float32 inputs.
Careful design of the mixed-precision compute graph is therefore unavoidable, especially because element-wise arithmetic operations introduce $3$ clock cycles of latency regardless of the underlying data type. 
Consequently, using the larger data type does not introduce additional latency overhead and in these particular cases it is beneficial to run the arithmetic operations at $32$-bit precision.

\section{Results}

\subsection{Latency Evaluation using the ULL Inference Engine}

We evaluate the ULL inference engine using end-to-end, memory-to-memory latency measurements that include input transmission, LPU execution, output transmission, and host-side communication overhead.
The experiments compare conventional Linux UDP networking with DPDK-based kernel bypass to quantify both the average latency and the timing variability introduced by the host networking stack.
Where applicable, we also compare floating-point I/O with low-bit-width data representations to determine how reducing the transmitted data volume affects overall performance.
The four benchmark models span a broad range of computational and I/O requirements in order to survey across compute-dominated workloads and data movement dominated latency bottlenecks.

\paragraph*{CakeNN model} 
For the CakeNN model, we compiled LPU programs requiring approximately $3585$ and $3604$ clock cycles for float16 and float32 input/output data types, respectively.
Given the $900$~MHz LPU clock frequency, these counts correspond to about $4$ microseconds.

\begin{figure}[htbp]
  \centering
  \includegraphics[width=\textwidth]{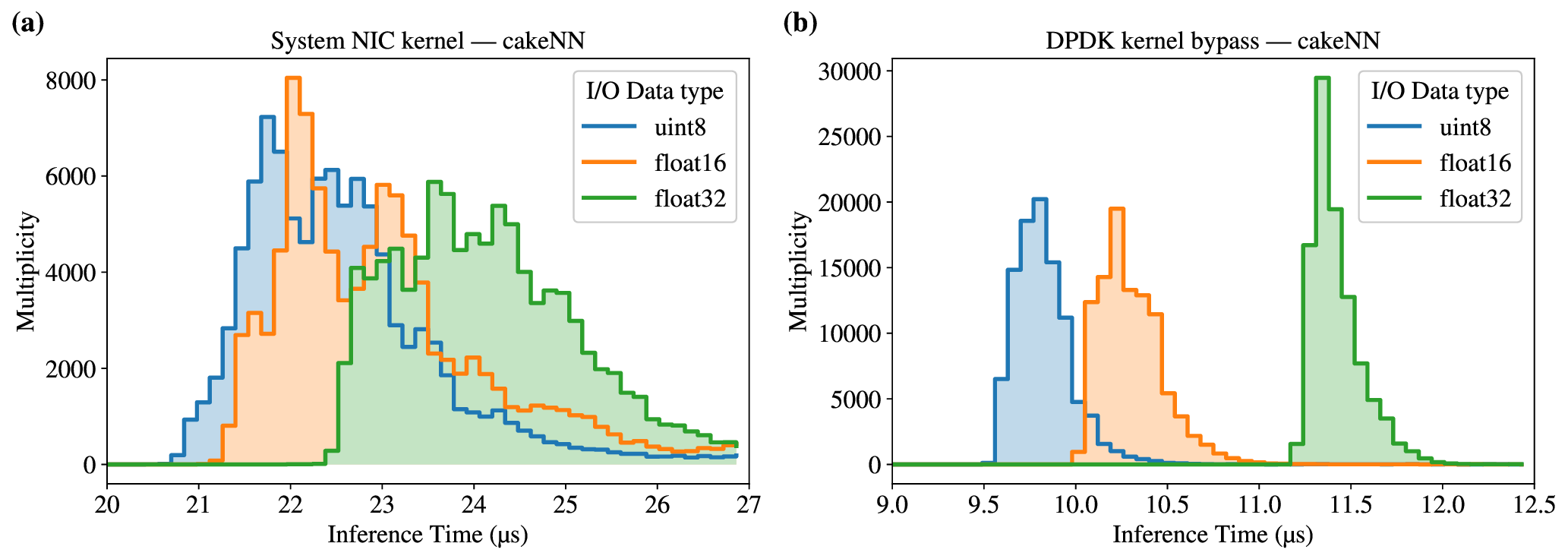}
  \caption{
    Inference-time distributions for the CakeNN model, measured over $10^5$ individual memory-to-memory inference loops with the conventional Linux UDP networking (a) and with DPDK kernel bypass (b) for uint8, float16, and float32 I/O data representations. 
    The measurements were performed using a $10$~Gbps Mellanox Technologies MT27800 Family [ConnectX-5] network interface, an AMD Alveo U250 FPGA, and a GC1 LPU card. 
    }
  \label{fig:inference-times-cakenn}
\end{figure}
Figure \ref{fig:inference-times-cakenn}  shows the results of our inference latency time measurement comparing the conventional Linux UDP networking against a DPDK-based kernel-bypass implementation. 
On the data-server side, a UDP socket was created using a C program, and raw UDP packets were constructed from the inference data before being sent to the FPGA. 
The IP and UDP headers, along with the corresponding checksums, were partially precomputed to speed up packet generation.
For the CakeNN model, the concatenated input consists of $256$ elements with either float16 or float32 data types. 
This corresponds to $2$ and $4$ of the $320$-byte C2C vectors, respectively, transmitted as inputs to the inference loop. 
The output consists of $46$ elements and fits into a single C2C vector in both cases.
This amount of data is transmitted in a loop that both starts and ends in the memory of the data server.

As a further optimization of the inference loop, we bind the process to specific CPU cores on the same non-uniform memory access (NUMA) node as the network card and prevent other processes from running on those cores. 
This prioritizes execution of the inference process and minimizes inference-time jitter.
Figure~\ref{fig:inference-times-cakenn}(a) shows distributions for float16, and float32 I/O data types.
The dominant histogram peaks are near $22.0$, and $23.8~\mu\mathrm{s}$ for these formats, respectively, rather than the arithmetic mean.
Although this is a substantial speedup compared with the millisecond timescale reported in Ref.~\cite{Shousha_2024}, the overall inference time remains much larger than the actual LPU compute time, which is of $\sim4~\mu\mathrm{s}$ scale.
This gap arises because the conventional Linux networking stack introduces several sources of latency and timing variability, including system calls, interrupt handling, scheduler preemption, kernel buffering, memory copies, and synchronization primitives. 
Although these mechanisms are acceptable for general-purpose networking workloads, they introduce nondeterministic execution behavior and significant packet-processing jitter under high-demand conditions~\cite{rizzo2012netmap,jeong2014mtcp} as we consider in this work.
Bypassing the kernel networking stack with DPDK, the communication latency is not only substantially lowered but also, and far more important in critical control systems, it is significantly more deterministic. 
For real-time feedback and control applications, predictable timing behavior is often much more critical than absolute peak performance~\cite{rizzo2012netmap,jeong2014mtcp,dean2013tail}.

DPDK-based kernel bypass uses a poll-mode execution model in which dedicated CPU cores continuously poll the network interface controller (NIC) queues directly from user space. 
This approach removes interrupt-driven wake-up delays and avoids operating-system scheduling interference during dataplane execution. 
Furthermore, DPDK utilizes preallocated hugepage-backed memory pools and zero-copy direct memory access (DMA) transfers, significantly reducing cache misses, memory allocation overhead, and packet-copy operations. 
Packet processing is additionally optimized through burst-oriented queue handling and lock-free ring buffers, enabling highly efficient continuous streaming at high data rates~\cite{dpdk_project,belay2014ix}.


The DPDK-based communication layer provides a lightweight and close-to-deterministic transport mechanism ideally suited for the ULL inference framework.
This ensures reliable data delivery and stable timing characteristics as required for continuous real-time streaming operations.
The improvement obtained by using the DPDK library for data-server-side transmission management is clearly visible in Fig.~\ref{fig:inference-times-cakenn}.
By eliminating system overhead, DPDK shifts the dominant CakeNN latency peaks downward by approximately $12~\mu\mathrm{s}$ across the plotted I/O formats.
Because of the increase in determinism, the measured latency distributions are also markedly narrower (reduced variability) for the DPDK case. 
In the panel (a) of Fig.~\ref{fig:inference-times-cakenn}, secondary peaks are visible in the inference-performance distribution, these are the indicators of the OS-related nondeterminism that intermittently disrupts the streaming inference flow.

Despite the notable improvement, I/O still remains a significant source of overhead during the inference call.
By examining other example models below, we will see how strongly I/O affects loopback inference latency.
Additionally, Fig.~\ref{fig:inference-times-cakenn} also shows an inference latency result that was achieved with a compressed I/O data format of $8$ bit representation. 
Although the compression algorith is described in below in Sec.~\ref{sec:IOcompression}, we note here that one can further descerase the inference latency below 10$\mu\mathrm{s}$--an arbitrary target of 100kHz inference rate.


\paragraph*{BES model} 
\begin{figure}[htbp]
  \centering
  \includegraphics[width=\textwidth]{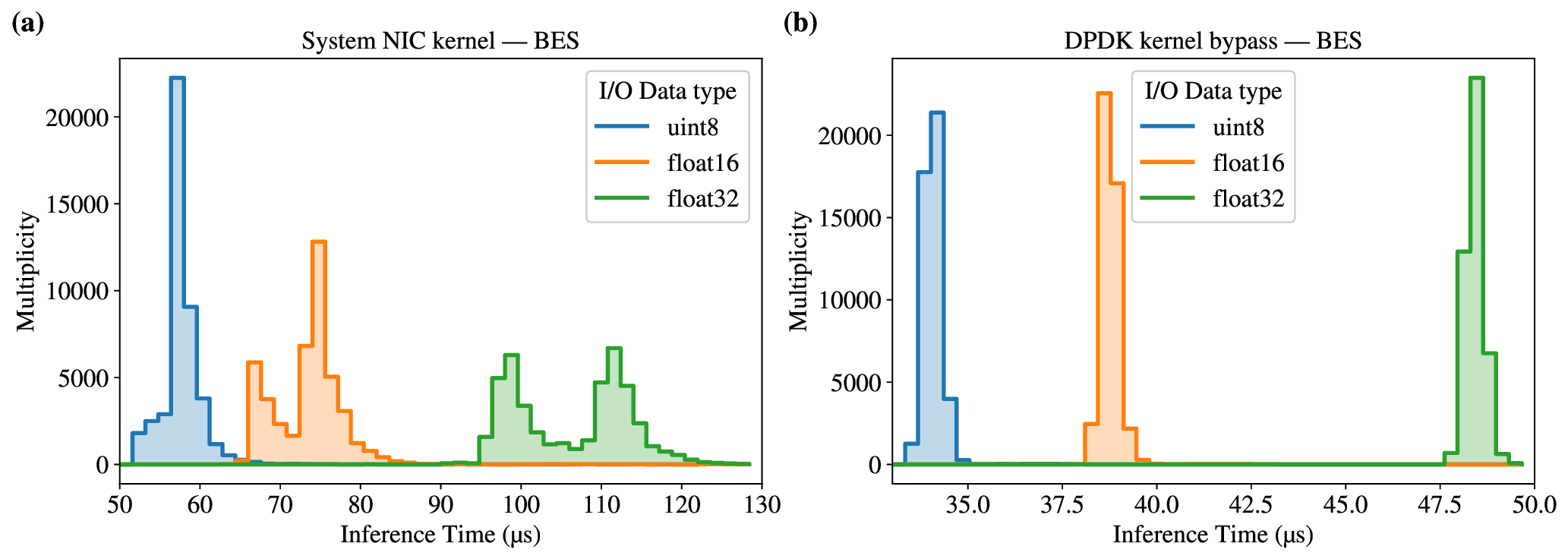}
  \caption{
      Inference-time distributions for the BES model, measured over $45000$ individual memory-to-memory inference loops with conventional Linux UDP networking (a) and with DPDK kernel bypass (b) for uint8, float16, and float32 I/O data representations.
      The measurements were performed using a $10$~Gbps Mellanox Technologies MT27800 Family [ConnectX-5] network interface, an AMD Alveo U250 FPGA, and a GC1 LPU card. 
      }
  \label{fig:inference-times-bes}
\end{figure}

Figure~\ref{fig:inference-times-bes}(a) shows that the BES inference latency versus bit-width of the I/O representation for the conventional Linux networking stack.
The model input is an array with shape $(80,8,8)$, corresponding to $5120$ elements per inference call.
For float16 I/O, this input requires $32$ C2C vectors and $64$ vectors for float32 representation 
while the compressed uint8 representation requires only $17$ input vectors---again agorithm described described in Sec.~\ref{sec:IOcompression}.
In all cases, the inference output occupies $4$ vectors, including the \emph{read}, \emph{write}, and \emph{notify} control messages required by the FPGA--LPU communication protocol.

The compiled LPU programs require $19407$, $19805$, and $21804$ clock cycles for uint8, float16, and float32 I/O data types, respectively. 
At the $900$~MHz LPU clock frequency, these cycle counts correspond to compute execution times of approximately $21.6~\mu\mathrm{s}$, $22.0~\mu\mathrm{s}$, and $24.2~\mu\mathrm{s}$.
The relatively small variation in compute time indicates that the much larger differences in the measured end-to-end latency arise primarily from the increasing volume of transferred data rather than from the model computation itself---for float32, inference accounts for only 25\% of the latency under conventional netwoking and just over 50\% for the kernel bypass.

Here under conventional networking, the uint8 distribution has dominant modes near $57.2~\mu\mathrm{s}$ while the float16 and float32 bit-width cases both show bimodal distributions around $70~\mu\mathrm{s}$ and $105~\mu\mathrm{s}$ respectively. 
Again, the DPDK kernel bypass both substantially lowers the latency and also suppresses latency variability as shown by the significantly narrower peaks near $34.2~\mu\mathrm{s}$, $38.6~\mu\mathrm{s}$, and $48.4~\mu\mathrm{s}$ for uint8, float16, and float32 I/O, respectively.
Compared with the raw LPU compute times, the Linux modes are approximately $2.7\times$, $3.4\times$, and $4.1$--$4.6\times$ longer for uint8, float16, and float32, respectively, while with DPDK these ratios are approximately $1.6\times$, $1.8\times$, and $2.0\times$.
Kernel bypass brings the full inference loop substantially closer to the accelerator execution time.
Nevertheless, even with DPDK, communication and control overhead account for approximately $12.6~\mu\mathrm{s}$, $16.6~\mu\mathrm{s}$, and $24.2~\mu\mathrm{s}$ beyond the compute program for the three I/O representations.

\paragraph*{DCNS-LSTM model} 
\begin{figure}[htbp]
  \centering
  \includegraphics[width=\textwidth]{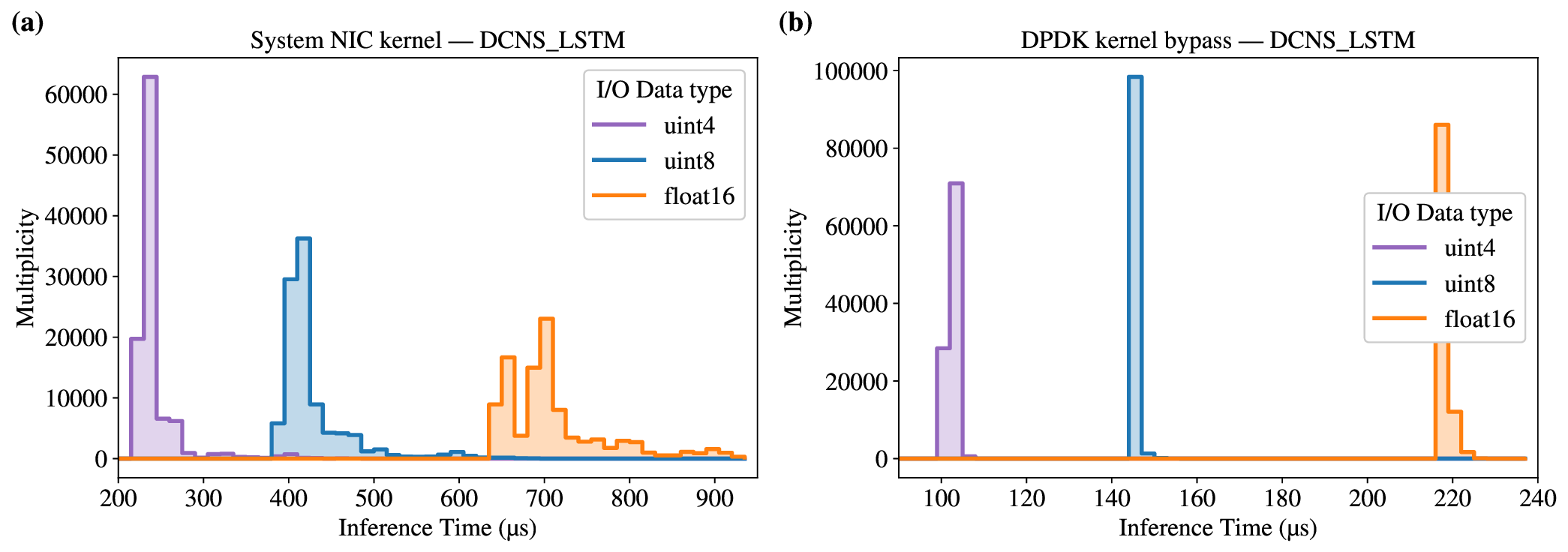}
  \caption{
      Inference-time distributions for the DCNS-LSTM model measured over $10^5$ individual memory-to-memory inference loops with conventional Linux UDP networking (a) and with DPDK kernel bypass (b). 
      The measurements were performed with a $10$~Gbps Mellanox Technologies MT27800 Family [ConnectX-5] network interface, an AMD Alveo U250 FPGA, and a GC1 LPU card. 
      }
  \label{fig:inference-times-dcns-lstm}
\end{figure}
For the DCNS-LSTM model, the $[1,10,8264]$-shaped float16 input data can be transferred to the LPU as $517$ C2C vectors.
Compared with the previous models, this represents a large increase in transmitted data volume.
Likewise, the inference output consumes $52$ vectors for transmission.
Although the compiled program consumes only $56361$ clock cycles on the LPU, corresponding to $62.6$ microseconds, the inference-latency histogram shown in the panel (a) of Fig.~\ref{fig:inference-times-dcns-lstm} demonstrates that I/O becomes the dominant bottleneck during inference.
With float16 I/O, the Linux-stack distribution has a dominant peak near $700~\mu\mathrm{s}$ and a long tail extending to nearly a millisecond. 
The compressed uint8 and uint4 distributions peak near $415$ and $235~\mu\mathrm{s}$, respectively.
These distributions clearly indicate the need for additional measures to alleviate the data-transmission bottleneck.

As before, the DPDK-based implementation shown in the panel (b) of Fig.~\ref{fig:inference-times-dcns-lstm} demonstrates that DPDK kernel bypass is not merely optional, but necessary for this latency regime if we continue to aim for multi-kHz-scale inference rates.
With DPDK, the dominant peaks are near $218~\mu\mathrm{s}$ for float16, $145~\mu\mathrm{s}$ for uint8, and $103~\mu\mathrm{s}$ for uint4 I/O.
For float16, the end-to-end modal latency is about $3.5$ times the $62.6~\mu\mathrm{s}$ compute time; the remaining approximately $155~\mu\mathrm{s}$ is attributable to data transfer and other loop overhead.
To address this issue arising for models with heavy I/O loads, we developed the compression technique that reduces I/O overhead described in detail in Sec.~\ref{sec:IOcompression}.
Briefly, the approach compresses the inference input on the data server, trasmits to the LPU in compressed form which decompresses on the LPU before inference evaluation.
The computed result is then compressed on the LPU chip, transmitted back to the data server, and finally decompressed there. 

\paragraph*{CookieML LSTM model} 
In addition to the lightweight CAKE-NN and the I/O-intensive DCNS-LSTM model, we evaluated another x-ray laser domain model that, like the BES model, has intermediate computational and resource requirements.
\begin{figure}[htbp]
  \centering
  \includegraphics[width=\textwidth]{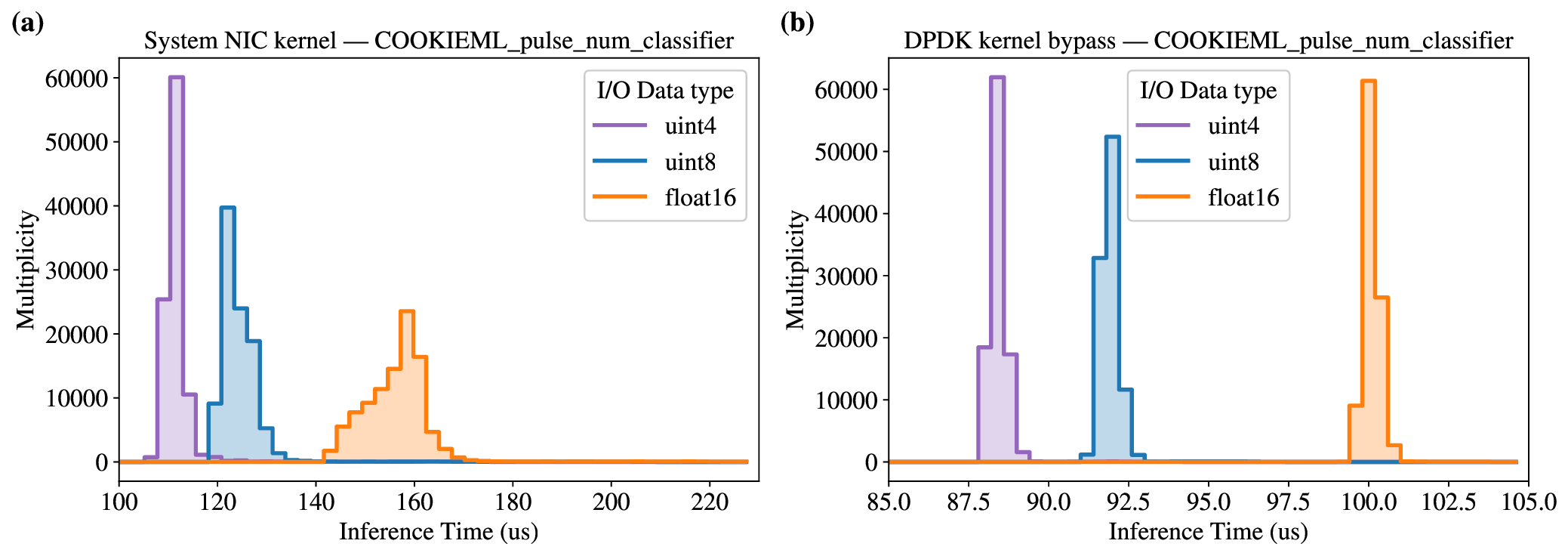}
  \caption{
      Inference-time distributions for the CookieML pulse number classification workflow measured over $10^5$ individual memory-to-memory inference loops with conventional Linux UDP networking (a) and with DPDK kernel bypass (b). 
      The measurements were performed with a $10$~Gbps Mellanox Technologies MT27800 Family [ConnectX-5] network interface, an AMD Alveo U250 FPGA, and a GC1 LPU card. 
      }
  \label{fig:inference-times-cookieml}
\end{figure}
The models introduced in Ref.~\cite{JackAPLML2025} form a modular pipeline for the real-time analysis of angular-streaking sinograms~\cite{Nick2018} from x-ray free-electron laser diagnostics.
The pipeline combines a convolutional denoiser with a bidirectional LSTM network.
The LSTM classifies the number of x-ray sub-spikes---the result of Self-Amplification of Spontaneous Emission (SASE)---into five categories indicating the number of so-called SASE sub-spikes: 0, 1, 2, 3, or 4+.
A set of down-stream ResNet-based models are chosen based on the up-stream classification: one model will extract the phase of a single sub-spike for case 1, another the relative phase difference between two sub-spikes and relative carrier frequencies and intensities for case 2, another similarly for the cases 3.
In case 4 the full fidelity image is sent to persistent storage for offline reconstruction. 

Since the downstream analysis is conditional on the shot-to-shot variation of the upstream results, we focus on a streaming inference implementation that combines the convolutional denoiser with the LSTM-based classifier into a single unit executed within one inference pass.
Our measurements capture the complete end-to-end data round trip and eliminate the additional synchronization and data-movement overhead between separate model components, which was not included in the latency measurements of Ref.~\cite{JackAPLML2025}.
Figure~\ref{fig:inference-times-cookieml} summarizes the measured end-to-end latency distributions for the combined denoiser and LSTM classifier.
With the conventional Linux networking stack, the distributions have modal peaks at approximately $158.5~\mu\mathrm{s}$, $122.1~\mu\mathrm{s}$, and $111.7~\mu\mathrm{s}$ for float16, uint8, and uint4 I/O data types, respectively.
DPDK kernel bypass substantially reduces both latency and jitter, producing narrow modal peaks near $100.0~\mu\mathrm{s}$ for float16, $92.0~\mu\mathrm{s}$ for uint8, and $88.4~\mu\mathrm{s}$ for uint4 compression encoding. 
These results further demonstrate the complementary benefits of low-precision I/O and kernel-bypass networking.
For comparison, Ref.~\cite{JackAPLML2025} reported inference latencies of $28.2~\mu\mathrm{s}$, $96.3~\mu\mathrm{s}$, and $61.4~\mu\mathrm{s}$ for the zero classifier, autoencoder, and pulse-number classifier that sum sequentially for $186~\mu\mathrm{s}$ for the compute alone.
Our combined denoiser-and-classifier program requires $70087$, $70020$, and $69680$ LPU clock cycles for float16, int8, and int4 I/O, respectively, corresponding to compute times of approximately $77.9$, $77.8$, and $77.4~\mu\mathrm{s}$ at $900$~MHz, already a 2.4x speedup.
The unified implementation executes the combined workflow on a single inference chip and overlaps the execution of its constituent model components. 
In addition, our solution encompasses the complete data path, starting and ending at the data server where the data are produced and consumed for edge utilization. 
This end-to-end perspective includes the input and output data movement between the data server and the inference hardware, rather than considering inference in isolation. 
In contrast, Ref.~\cite{JackAPLML2025} evaluates the latency of the neural inference pipeline on the inference hardware itself, reporting a low-latency implementation for real-time XFEL diagnostics but fails to include the data-transfer overhead associated with moving data between the data server and the inference machine in its reported inference latency. 
Our evaluation captures the latency and throughput of the complete edge-inference workflow, including both computation and the associated I/O data movement, thus providing a more complete end-to-end characterization of the system under realistic utilization conditions.

In the future, we plan to further optimize the FPGA design by performing zero-padding to the nearest higher multiple of the $320$-byte C2C vectors directly on the FPGA rather than transmitting padded data between the FPGA and the data server. 
We also intend to truncate the inference result to the useful payload directly on the FPGA before streaming it back to the data server or control actuator. 
Increasing the bandwidth between the data server and the FPGA to $100$~Gbps would further reduce latency as well.
We selected the $10$~Gbps server-to-FPGA link because this class of interface is commonly available when connecting to existing critical instrumentation, including fusion-plasma control systems and XFEL instruments.
Despite this relatively bandwidth-limited link, the measured end-to-end inference latencies are nevertheless already in the useful microsecond range.
Replacing this segment with a direct $100$~Gbps connection to the inference system is expected to reduce communication overhead and bring end-to-end latency closer to the LPU's bare compute time.
This anticipated improvement remains to be confirmed experimentally.

\section{Discussion}
\subsection{Reducing the I/O bottleneck via data compression} \label{sec:IOcompression}

To address data transfer bottlenecks, we use a low-precision number representations to compress transmitted data while maintaining high accuracy. 
The memory demands of large language models have already driven the development of the Open Compute Project (OCP) Microscaling Formats (MX) Specification~\cite{OCPMX}, along with formats such as 4-bit NVFP4 that enable efficient low-precision inference~\cite{nvidia-nvfp4}.
These approaches have been successfully applied in quantizing weights and activations of the DeepSeek-R1-FP4 model, demonstrating the feasibility of 4-bit inference for large language models~\cite{deepseek2025r1,nvidia_deepseek_nvfp4}.
In this work, although we are focused on scientific models rather than LLMs, we implement both server-side and inference-side data compression and decompression algorithms to reduce data transmission.
For simplicity, and to demonstrate the effectiveness of the proposed approach, we do not implement a full low-bit-width floating-point standard. 
Instead, we limit the current investigation to fixed-point number representations.
In contrast to other approaches that aim to minimize the memory footprint of the models, we apply compression to the transmitted data itself. 
A related strategy is pursued in on-chip compression ASICs for x-ray pixel detectors, which reduce the data volume at the sensor before it is transmitted~\cite{rasheedi2025mac}.
We aim to represent the fixed numbers with two levels of compression using uint8 and uint4 data types. 
With this encoding, we compress both the magnitudes and signs of the numbers.
This is done by first scaling the data to the interval $[0.0, 1.0]$:
\begin{equation}
  S = \frac{\left(A - \min(A)\right)}{\max(A)-\min(A)}\;, \label{eq:S}
\end{equation}
where $A$ represents the raw data to be compressed, either in float16 or float32 format, and $S$ denotes the scaled array.
For multidimensional data, the reductions $\min$ and $\max$ can be evaluated along selected axes, resulting in array-valued $\min(A)$ and $\max(A)$---we revisit this case later. 
For now, we assume that the reduction is performed over the entire array, producing scalar offset and scaling factors.
After scaling the data, we encode the transmitted fixed-point values using the most significant $8$ or $4$ bits before sending them over the QSFP channels.
This requires careful design of the underlying numerical procedure.
The main idea is to multiply the scaled values $S$ by either $2^8$ or $2^4$, depending on the target encoding bit width.
However, because of numerical-accuracy limitations in the float16 and float32 data formats, some resulting values may exceed the upper limit of the $[0.0, 2^b]$ interval, where $b\in\{4,8\}$ denotes the target compression bit width.
To handle these edge cases, we clamp any values outside the interval to the nearest boundary:
\begin{equation}
  A^{b}_{\textrm{en}} = \textrm{round}\left(\textrm{clamp}(2^b\cdot S)\right). \label{eq:Aen}
\end{equation}
Among the possible rounding strategies, we use round-half-to-even, the default rounding mode of IEEE~754~\cite{ieee754_2019}: values exactly halfway between two integers are rounded to the nearest even integer.
After the compressed data are transmitted to the LPU chip, decompression is performed using
\begin{equation}
  A_{\textrm{de}} = \alpha\cdot A^{b}_{\textrm{en}} + \beta\;, \label{eq:Ade}
\end{equation}
where
\begin{equation}
  \beta = \min(A) \label{eq:beta}
\end{equation}
and
\begin{equation}
  \alpha = \frac{\max(A)-\beta}{2^b} \label{eq:alpha}
\end{equation}
are the offset and scaling factors, respectively.
This scale-and-offset representation corresponds to the asymmetric affine quantization scheme widely used for integer-arithmetic neural-network inference~\cite{jacob2018quantization}.
The factors $\beta$ and $\alpha$, determined on the data server, are also transmitted to the LPU chip together with the inference input payload.

Because the smallest addressable data unit on conventional computers is $8$ bits, the $4$-bit compression approach requires additional steps to realize its advantage.
We therefore use $8$-bit integers, each storing two $4$-bit encoded values.
Thus, the compression and decompression stages are accompanied by nibble- and byte-level packing and unpacking stages, implemented on both the data server and the LPU.

In relation to the LPU data layout organized into $320$-element vectors, the most efficient way of implementing the $4$-byte packing/unpacking kernels is to align with this hardware constraint.
That is, we divide the encoded data array $A^{(4)}_{\textrm{en}}$ into two pieces $A^{(4)}_{\textrm{en},1}$ and $A^{(4)}_{\textrm{en},2}$ in a way that the number of LPU vectors encompassing $A^{(4)}_{\textrm{en},1}$ is exactly the same or greater by one than the number of LPU vectors needed to store $A^{(4)}_{\textrm{en},2}$.
With these splits, the final encoded data are obtained via a bitshift by $4$ and a bit-wise \textrm{or} operation as follows:
\begin{equation}
  A^{(4)}_{\textrm{en,packed}} = \left(A^{(4)}_{\textrm{en},1} << 4\right) \;|\; A^{(4)}_{\textrm{en},2}\;.
\end{equation}
The compressed data $A^{8}_{\textrm{en}}$ or $A^{(4)}_{\textrm{en,packed}}$ are then sent in the form of UDP packets to the FPGA that manages the inference loopback. 
This approach enables us to utilize the full bitwidth of the underlying $8$ and $4$ bit number representation and achieve the highest possible accuracy during inference, as will be discussed later in this section.

Using the presented uint8 encoding scheme, we reduced the transmitted input data in the CAKE-NN inference loop to a single LPU vector, further improving the inference-latency distribution, as shown in Fig.~\ref{fig:inference-times-cakenn}.
We did not encode the result streamed back to the data server because it already fits into a single LPU vector, which is the smallest data unit on the LPU.
Similarly, $4$-bit encoding of the input data would not provide additional speedup.
However, the usage of the I/O compression introduces another important consideration: preparing the compressed data requires additional processing time.
On the LPU chip, this task, which represents only a fraction of the compute program, does not add notable overhead to the overall inference process.
On the data server, however, the situation is different.
We implemented the encoding/decoding algorithm using the NumPy library, taking $22.8$ microseconds on average to compress a single input vector.
This time is larger than the DPDK uint8 inference latency, whose modal peak is near $9.8~\mu\mathrm{s}$ in Fig.~\ref{fig:inference-times-cakenn}, raising a question about the practical usability of host-side compression.

The situation is similar for the DCNS-LSTM model.
Using uint8 encoding, the original $517$ input vectors can be reduced to $260$ vectors, while uint4 encoding reduces the input to $131$ LPU vectors.
For this model, we also compress the inference output directly on the LPU chip, resulting in $27$ and $14$ output vectors for the uint8 and uint4 encodings, respectively.
\begin{table}[htbp]
  \centering
  \begin{tabular}{lcccccc}
    \hline
    I/O & LPU & LPU & LPU I/O & On-host & On-host & avg. DPDK\\
    data type  & clock cycles & compute time & vector count & encoding & decoding & latency  \\
    \hline
    float16 & $56426$ & $62.7~\mu s$ & $517/52+3$ & -- & -- & $219\mu s$ \\
    uint8 & $52727$ & $58.6~\mu s$ & $260/27+3$ & $257\mu s$ & $15.8\mu s$ & $145\mu s$\\
    uint4 & $49032$ & $54.5~\mu s$ & $131/14+3$ & $265\mu s$ & $36.3\mu s$ & $102\mu s$ \\
    \hline
  \end{tabular}%
  \caption{Summary of time scales and I/O-compression characteristics of LPU inference programs compiled for the DCNS-LSTM model. 
  The LPU compute time was evaluated from the required clock cycles and using the $900$MHz clock frequency of the LPU chip.
  The compression/decompression overhead is already included in the compute time. The table also summarizes the associated compression/decompression overhead on the data server and the averaged inference latency.
  The transmission overhead of the \emph{read}, \emph{write} and \emph{notify} commands are accounted for by $+3$ extra vectors on the output channel.} \label{tab:dcns-lstm-compression-summary}
\end{table}

Figure~\ref{fig:inference-times-dcns-lstm} shows that low-bit-width encoding reduces the modal latency with both networking implementations.
The Linux-stack distributions peak near $700~\mu\mathrm{s}$ for float16, $415~\mu\mathrm{s}$ for uint8, and $235~\mu\mathrm{s}$ for uint4 I/O.
The corresponding DPDK peaks are near $218$, $145$, and $103~\mu\mathrm{s}$, respectively. 
These are histogram modes, whereas Table~\ref{tab:dcns-lstm-compression-summary} reports averaged DPDK latencies.

According to the reported clock cycle counts shown in Table~\ref{tab:dcns-lstm-compression-summary}, the compression and decompression overhead is amortized by the reduced transmission overhead: the overall compute program running on LPU takes less time when I/O compression is applied.
However, the host-side compression and decompression overhead is too large to ignore.
For uint8 encoding, the host server spends $257~\mu s$ on compression and $15.8~\mu s$ on decompression, which together exceed the averaged DPDK inference latency of $145~\mu s$.
The situation is even more restrictive for uint4 encoding, where host-side compression and decompression require $265~\mu s$ and $36.3~\mu s$, respectively, compared with an averaged DPDK inference latency of only $102~\mu s$.
Thus, although low-bit-width I/O compression reduces the LPU vector count and improves the measured inference latency, a practical implementation must move the compression and decompression workload away from the host CPU, for example, to a dedicated FPGA-based network interface~\cite{firestone2018azure}.
Additionally, such an FPGA could take over the functionality of the gatekeeper FPGA interfacing with the LPU chip.
By combining the two FPGAs into a single custom FPGA network card, we could potentially further improve the efficiency of the inference engine by eliminating the UDP transmission stages from the design.
Such a solution would enable the inference engine to operate with optimized I/O data transmission and very low associated overhead.
We leave the exploration of this improvement for future work.

Let us now revisit the case in which data compression is applied to a multidimensional array along a selected axis.
This case leads to the same block structure of the compressed data as in the aforementioned block-floating-point encoding standard~\cite{OCPMX}.
The number of blocks is determined by the number of elements along the remaining axes: the minimum and maximum are evaluated for each slice along the selected axis.
In the evaluation of Eq.~(\ref{eq:S}), the $\min(A)$ and $\max(A)$ tensors are broadcast over the chosen axis, and the scaling factors $\alpha$ and $\beta$ become vectors as well.
This approach may reduce the compression time overhead because the reductions can be performed in batches.
Combined with an FPGA-based compression/decompression approach, this procedure can be pipelined with data streaming.

\subsection{Numerical Validation of Low-Precision ULL Inference}

After analyzing the inference process from a timing perspective, we also need to examine its numerical accuracy to justify its applicability to realistic scenarios.
Without sufficient numerical accuracy, the ported AI models could easily lose predictive power despite their fast evaluation.
To examine this aspect of the developed design, we compared the results retrieved from the inference engine with those from the Torch oracle model evaluated directly on the data server.
\begin{figure}[htbp]
  \centering
  \includegraphics[width=\textwidth]{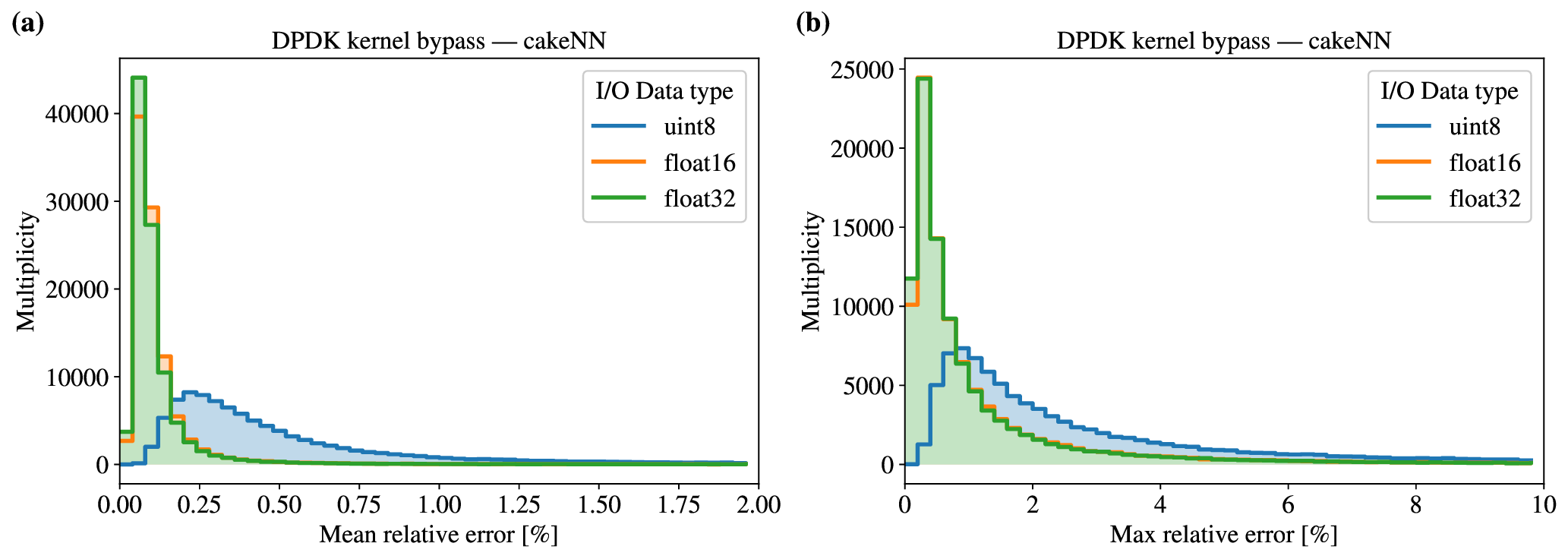}
  \caption{
      Distributions of (a) mean and (b) maximum relative errors for the CakeNN model, evaluated over the same memory-to-memory inference-loop configuration used in Fig.~\ref{fig:inference-times-cakenn}. 
      The error metrics compare the results retrieved from the ULL inference engine with the corresponding Torch oracle outputs evaluated at float32 precision. 
      The histograms show the numerical accuracy obtained for the tested I/O data representations after applying the corresponding I/O compression and decompression steps.}
  \label{fig:compression-errors-cakenn}
\end{figure}
We begin the accuracy analysis with the CAKE-NN model.
Figure~\ref{fig:compression-errors-cakenn} shows the distributions of mean and maximum relative errors between the inference results and the float32 oracle.
The most frequent mean relative errors are approximately $0.25\%$ for uint8 and below $0.1\%$ for float16 and float32. 
The uint8 distribution has a sparse tail extending to about $2\%$.
In the maximum-error distributions, the dominant peak is near $1\%$ for uint8 and below $0.5\%$ for the floating-point formats, with sparse uint8 cases approaching $10\%$.
These larger relative errors arise primarily when an oracle output is small in magnitude; we note that in many control situations, the actuator controls will likely leverage higher magnitude outputs to make corrective actions in e.g. accelerator or reactor control systems.

\begin{figure}[htbp]
  \centering
  \includegraphics[width=\textwidth]{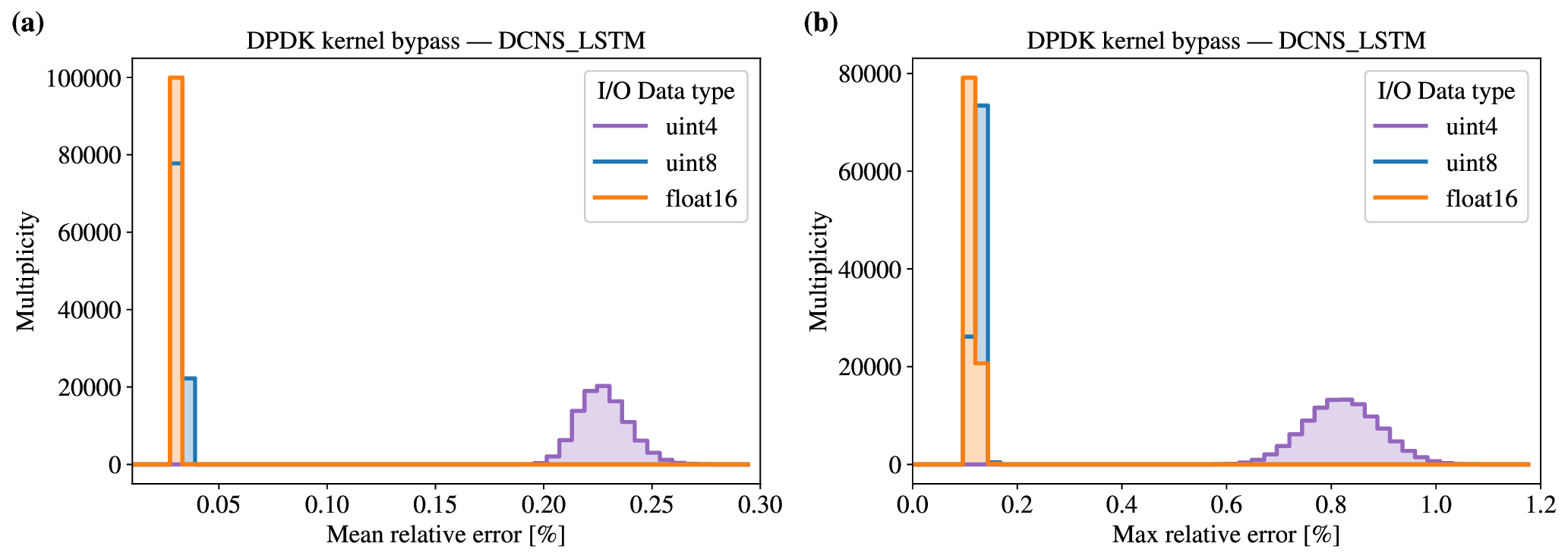}
  \caption{Distributions of (a) mean and (b) maximum relative errors for the DCNS-LSTM model, evaluated over the same memory-to-memory inference-loop configuration used in Fig.~\ref{fig:inference-times-dcns-lstm}. The error metrics compare the results retrieved from the ULL inference engine with the corresponding Torch oracle outputs evaluated at float32 precision. The histograms show the numerical accuracy obtained for the tested I/O data representations after applying the corresponding I/O compression and decompression steps.}
  \label{fig:compression-errors-dcns-lstm}
\end{figure}
The DCNS model requires to transfer much more data for the inference.
Therefore, the question of data compression becomes more important in this case.
The error metrics in Fig.~\ref{fig:compression-errors-dcns-lstm} show that the relative-error distributions remain small for all tested I/O representations.
The histogram modes for uint4 are approximately $0.22\%$ mean relative error and $0.82\%$ maximum relative error.
For uint8, the corresponding modes are about $0.03\%$ and $0.12\%$, while for float16 they are about $0.03\%$ and $0.10\%$.
The distributions have tails beyond these modal values, particularly for uint4.
Thus, even the most aggressive uint4 compression preserves sub-percent relative accuracy for the DCNS-LSTM model, while uint8 compression approaches the numerical accuracy of the float16 baseline.
These numerical results justify the applicability of the low-bit-width compression approach which can also significantly improve inference latency as shown in Fig.~\ref{fig:inference-times-dcns-lstm}.

The numerical-accuracy results presented here cover only the CakeNN and DCNS-LSTM models. 
We also evaluated BES and CookieML models and observed similar results across the tested I/O formats.
Therefore, we omit those results for brevity.
In future work, we plan to implement these compression algorithms directly on FPGA chips, integrating the computational workload associated with on-host compression and decompression into the C2C interface.
We also plan to investigate the possibility of implementing block-floating-point standards in the outlined ULL inference design.

\section{Conclusion}
In this work we have developed and experimentally validated an ultra-low-latency inference engine that combines deterministic LPU execution with an FPGA-based gate-keeping interface and a network-connected data server.
Unlike evaluations that consider accelerator execution in isolation, our measurements capture complete batch-size-one, memory-to-memory inference loops, including input transmission, model execution, output transmission, and host-side communication overhead.
The engine was evaluated using four scientific machine learning workloads spanning fusion-energy diagnostics and x-ray free-electron laser applications: CAKE-NN, BES, DCNS-LSTM, and the CookieML denoiser and pulse-number classifier.
Together, these models cover a broad range of architectures and data-transfer requirements, from lightweight feed-forward networks to recurrent and composite pipelines with strongly I/O-limited execution.

The results demonstrate that accelerator compute time alone is not sufficient to characterize the performance of an edge-inference system.
For CAKE-NN, the LPU program requires about $4~\mu\mathrm{s}$, while the dominant peaks in the end-to-end Linux distributions span approximately $21.8$--$23.8~\mu\mathrm{s}$.
With DPDK kerne-bypass networking, the modal peaks fall to approximately $9.8$--$11.4~\mu\mathrm{s}$, a reduction of about $12~\mu\mathrm{s}$, and the distributions become substantially narrower as operating-system scheduling, interrupt, and packet-processing variability is reduced.
The same trend is visible for the BES model, for which the DPDK modal latencies range from $34.2~\mu\mathrm{s}$ for uint8 I/O to $48.4~\mu\mathrm{s}$ for float32 I/O, and for the combined CookieML workflow, whose DPDK modes range from $88.4~\mu\mathrm{s}$ for uint4 to $100.0~\mu\mathrm{s}$ for float16 I/O data types.
These measurements show that kernel-bypass networking lowers the latency and narrows the observed distributions, improving timing predictability for closed-loop scientific control.

The DCNS-LSTM model provides the clearest demonstration of the I/O bottleneck.
Although the uncompressed float16 program requires only $62.7~\mu\mathrm{s}$ of LPU computation time, its large input and output tensors require $517$ and $52$ LPU vectors, respectively.
The DPDK histogram distribution peaks near $218~\mu\mathrm{s}$, with an average latency of approximately $219~\mu\mathrm{s}$.
This difference confirms that deterministic, high-performance data movement must be treated as part of the inference architecture, rather than as an external concern.
Our end-to-end methodology consequently provides a more realistic measure of deployable edge performance than accelerator-only timing.

Low-bit-depth I/O compression further reduces the cost of data movement.
For DCNS-LSTM, int8 and int4 encoding reduce the input transfer from $517$ vectors to $260$ and $131$ vectors and reduce the output transfer from $52$ vectors to $27$ and $14$ vectors, respectively.
The corresponding DPDK inference latency decreases from $219~\mu\mathrm{s}$ for float16 to $145~\mu\mathrm{s}$ for int8 and $102~\mu\mathrm{s}$ for int4.
This reduction is achieved without a prohibitive loss of numerical accuracy: the DCNS-LSTM error histograms peak near $0.22\%$ mean and $0.82\%$ maximum relative error for uint4, while the uint8 error distributions approach the float16 baseline.
For CAKE-NN, the uint8 mean relative-error distribution is concentrated well below $1\%$, although it has a sparse tail extending to about $2\%$.
These findings establish low-precision transmission as an effective method for trading a small amount of numerical accuracy for a substantial reduction in end-to-end latency.

The remaining limitation is the cost of performing compression and decompression on the host CPU.
For the larger DCNS-LSTM workload, the measured host-side encoding and decoding times exceed the compressed DPDK inference latency, offsetting the benefit obtained on the communication path.
Future implementations should therefore move scaling, reduction, packing, and unpacking operations onto an FPGA located at the sensor or network interface, where these transformations can be pipelined with data acquisition and transmission, a direction also identified for FPGA-based inference in the DIII-D plasma control system~\cite{dave2026diiid}.
The same device could incorporate the current gatekeeping functionality, perform padding and output truncation locally, and connect to the LPU through the deterministic C2C interface, potentially eliminating additional UDP transfers within the system.
Increasing the server-to-FPGA bandwidth to $100$~Gbps and investigating block-wise or block-floating-point encodings are additional opportunities to reduce I/O latency.

The measured histograms also contain low-frequency, longer-latency tails. 
In a real-time instrument, an outlier that misses a control deadline could compromise the usefulness of that inference result, even when typical latency is low.
Characterizing and mitigating these tail events is important for a dependable control system, but is beyond the scope of this study of demonstrating the feasibility of the inference architecture itself rather than a hard real-time guarantee.
Potential engineering measures include replacing the general-purpose network path with a dedicated FPGA-based interface and integrating the gatekeeping FPGA directly at the measurement instrument, thereby removing the current $10$~Gbps server-to-FPGA transfer from the acquisition path.
The inference loop could also be decoupled from result completion so that a late result does not prevent the next scheduled inference from being launched. 
Deadline monitoring and an explicit policy for late outputs, redundant inference loops or fallback control would be needed.
Together, these measures could move the system toward use in critical applications, subject to further worst-case latency characterization and validation on the target instrument.

Overall, these results demonstrate sub-millisecond streaming inference in the measured workloads, while reliable closed-loop deployment also requires managing end-to-end latency tails.
The combination of statically scheduled LPU execution, FPGA-based sensor interfacing, kernel-bypass networking, and hardware-assisted low-precision data movement provides a practical path toward tightly coupled AI-enabled feedback systems for fusion experiments, XFEL facilities, and other high-rate scientific instruments.

\section{Acknowledgment}
\section*{Acknowledgments}

This research was supported by the Ministry of Culture and Innovation and the National Research, Development and Innovation Office within the Quantum Information National Laboratory of Hungary (Grant No. 2022-2.1.1-NL-2022-00004).
The inference specific hardware and the compilation and streaming design support for CAKE-NN and BES models used here was supported by the United States Department of Energy, Office of Science, Fusion Energy Science under Grant Number FWP 101046.
The streaming design support for DCNS-LSTM and CookieML models used here was supported through the SLAC's LCLS by the U.S. Department of Energy, Office of Science, Office of Basic Energy Sciences under Contract No. DE-AC02-76SF00515.
The benchmarking of the compiled models leveraged the SLAC Sandbox for Streaming AI (S3AI), a testbed for sensor-to-actions ML-accelerated computational streams, itself supported historically via internal SLAC Lab Directed Research and Development (LDRD) and more recently as an Infrastructure Partnership capability 
supported by the US Department of Energy, Office of Science, Office of Advanced Scientific Computing Research, under the American Science Cloud project award number DE-SCL0000151.
This material is also based upon work supported by the U.S. Department of Energy, Office of Science, Office of Fusion Energy Science under Field Work Proposal FWP-101046 and the BES model was developed as part of the Genesis Mission National Science and Technology Challenges under FWP-101583.
The CAKE-NN model was based upon work supported by the U.S. Department of Energy, Office of Science, Office of Fusion Energy Sciences, using the DIII-D National Fusion Facility, a DOE Office of Science User Facility, under Award Nos. DE-FC02-04ER54698, DE-AC05-00OR22725, and DE-AC52-07NA27344.
The convergence of emerging commercial technology, academic research, and national lab capabilities represents the spirit of the US Department of Energy's Genesis Mission under the auspices of which this work was performed.

The authors acknowledge the use of generative AI tools for proofreading and language refinement aid during the preparation of this manuscript.
Figures \ref{fig:ULL_design} and \ref{fig:FPGA_design} were created using generative artificial intelligence.
Generative AI was also used to assist in constructing the DPDK-based code with manual construction of the UDP packet headers for transmission.

\section*{Author Declarations}
This report was prepared as an account of work sponsored by an agency of the United States Government. 
Neither the United States Government nor any agency thereof, nor any of their employees, makes any warranty, express or implied, or assumes any legal liability or responsibility for the accuracy, completeness, or usefulness of any information, apparatus, product, or process disclosed, or represents that its use would not infringe privately owned rights. 
Reference herein to any specific commercial product, process, or service by trade name, trademark, manufacturer, or otherwise does not necessarily constitute or imply its endorsement, recommendation, or favoring by the United States Government or any agency thereof. 
The views and opinions of authors expressed herein do not necessarily state or reflect those of the United States Government or any agency thereof.

\subsection*{Conflict of Interest}


The authors have no conflicts to disclose.

\subsection*{Author Contributions}

Peter Rakyta and Gregory Morse contributed equally to the design and development of the ULL inference engine, including the host-server communication stack, refinement of the FPGA implementation, and composition of the multi-precision LPU compute programs as well as cycle-optimized efficient implementation. Villam Barna contributed to the development of the convolution module used by the edge-inference AI models. Benjamin Mencer contributed to the development and training of the evaluated models. Ryan Coffee coordinated the model development and evaluation workflow and contributed to the preparation of the manuscript. Benjamin Mencer and Peter Rakyta also contributed to the preparation of the manuscript.

\bibliography{references,rnc_refs,Coffee}

\end{document}